%% file: main.tex
\documentclass[final,5p,times,twocolumn]{elsarticle}
\usepackage{amsmath,amssymb,graphicx,booktabs}
\usepackage[hidelinks,pdfauthor={Hang Xu, Chen Long, Bing Wang, Zhen Dong}]{hyperref}

\biboptions{numbers,sort&compress}
\journal{Information Fusion}
\begin{document}
\begin{frontmatter}
\title{Physical-Prior-Guided Camera--Sonar Fusion for Underwater Metric Depth Estimation}  
\author[1]{Hang Xu\fnref{orcid}}
\ead{190107xh@whu.edu.cn}
\author[1]{Chen Long\corref{cor1}}
\ead{chenlong107@whu.edu.cn}
\author[2]{Bing Wang\corref{cor1}}
\ead{bingwang@polyu.edu.hk}
\author[1]{Zhen Dong}
\ead{dongzhenwhu@whu.edu.cn}
\cortext[cor1]{Corresponding authors.}
\fntext[orcid]{ORCID (Hang Xu): 0009-0004-0577-0116}
\affiliation[1]{organization={State Key Laboratory of Information Engineering in Surveying, Mapping and Remote Sensing, Wuhan University},
            city={Wuhan},
            postcode={430079}, 
            country={China}}
\affiliation[2]{organization={Department of Aeronautical and Aviation Engineering, The Hong Kong Polytechnic University},
            city={Hung Hom},
            state={Kowloon},
            country={Hong Kong Special Administrative Region of China}}
\begin{abstract}
Cameras and forward-looking sonars provide complementary information for underwater 3D perception, with cameras capturing rich visual structure and sonars providing accurate range measurements.
However, the inherent elevation ambiguity of forward-looking sonar makes it challenging to integrate acoustic range measurements with visual structure for accurate scene geometry recovery.
To address this issue, we propose the Slope Prior Adjustment (SPA) framework. 
Unlike existing data-driven approaches, SPA achieves accurate cross-modal fusion by constructing physical priors. 
Our key observation is that acoustic echo intensity carries information about local surface structure. 
On this basis, we first derive the Slope prior from the sonar imaging model to recover coarse scene geometry.
Subsequently, we design a vision-guided refinement network that utilizes the structural information provided by images to adaptively refine the 3D scene geometry. 
Experimental results on the benchmark dataset demonstrate that SPA reduces depth RMSE by 40.9\% compared with the existing baseline, while recovering 3D surfaces with higher geometric fidelity.
Further evaluations on unseen scenes and different sensor configurations demonstrate SPA's ability to generalize, with an 85.4\% reduction in median absolute range error in a real-world zero-shot test. 
The code will be made publicly available at \url{https://github.com/WHU-USI3DV/SPA}.

\end{abstract}


\end{frontmatter}
\input{sections/intro2}
\input{sections/RW2.tex}

\input{sections/methods}

\input{sections/experiments}

\input{sections/conclusion}

\section*{CRediT authorship contribution statement}
\textbf{Hang Xu:} Writing - Original Draft, Methodology, Visualization. \textbf{Chen Long:} Writing - Review \& Editing, Conceptualization. \textbf{Bing Wang:} Writing - Review \& Editing, Supervision. \textbf{Zhen Dong:} Writing - Review \& Editing, Supervision, Funding Acquisition, Resources.
\section*{Acknowledgments}
This study was supported by the National Natural Science Foundation of China (Grant No.~42571521) and the Key Research and Development Project of the Hubei Provincial Technology Innovation Program (Grant No.~2025BEB011).

\section*{Declaration of competing interest}
The authors declare that they have no known competing financial interests or personal relationships that could have appeared to influence the work reported in this paper.

\section*{Data availability}
The original SonarSweep dataset (O) is available on \href{https://huggingface.co/datasets/Lingpenghaha/Sonarsweep_dataset/tree/main}{Hugging Face}. The Underwater Multimodal Diver Dataset (UMDD) is available on \href{https://doi.org/10.5281/zenodo.23877440}{Zenodo (doi:10.5281/zenodo.23877440)}. The authors will make the additional simulated dataset (E) publicly available upon acceptance of this article.

\section*{Declaration of generative AI and AI-assisted technologies in the manuscript preparation process}
The authors used Codex and DeepSeek Harness to assist with manuscript drafting and revision and to support the implementation of the experiments. These tools did not directly generate the reported experimental results or figures. The authors reviewed the work, revised the manuscript as needed, and take full responsibility for its content.

\bibliographystyle{elsarticle-num-names}
\bibliography{main_ref}
\appendix
\input{sections/appendix}
\end{document}

%% file: sections/intro2.tex
\section{Introduction}\label{sec:intro2}

Underwater 3D perception provides essential spatial information for environmental understanding and decision-making, 
supporting applications such as autonomous navigation \citep{pan2026visorobustunderwatervisualinertialsonar}, 
marine environmental surveys \citep{zhong2025cuttingedge3dreconstructionsolutions}, 
and underwater facility inspection \citep{archieri2026insso3dinertialnavigation3d,phung2025oasisrealtimeoptiacousticsensing}. 
These applications rely on accurate knowledge of the geometry and spatial arrangement of underwater environments. 
Recovering accurate scene geometry from available sensory observations is therefore fundamental to reliable underwater perception and autonomous operations.

Different underwater sensors provide complementary observations of the same scene. 
Among widely used underwater sensors, cameras capture rich texture and structural details, while forward-looking sonars provide accurate range measurements \citep{negahdaripour2007epipolargeometryoptiacousticstereoimaging}. 
Their complementary sensing capabilities offer the potential to recover scene geometry with both rich spatial details and accurate metric information \citep{leite2024fusingheterogeneous,leite2025multimodalinformationfusion}. 
Effectively exploiting these complementary cues to recover accurate scene geometry is a key research problem in underwater 3D perception, with dense metric depth estimation being a representative task \citep{zhou2025waterhenerf}.

\begin{figure*}[t]
    \centering
	\includegraphics[width=\textwidth]{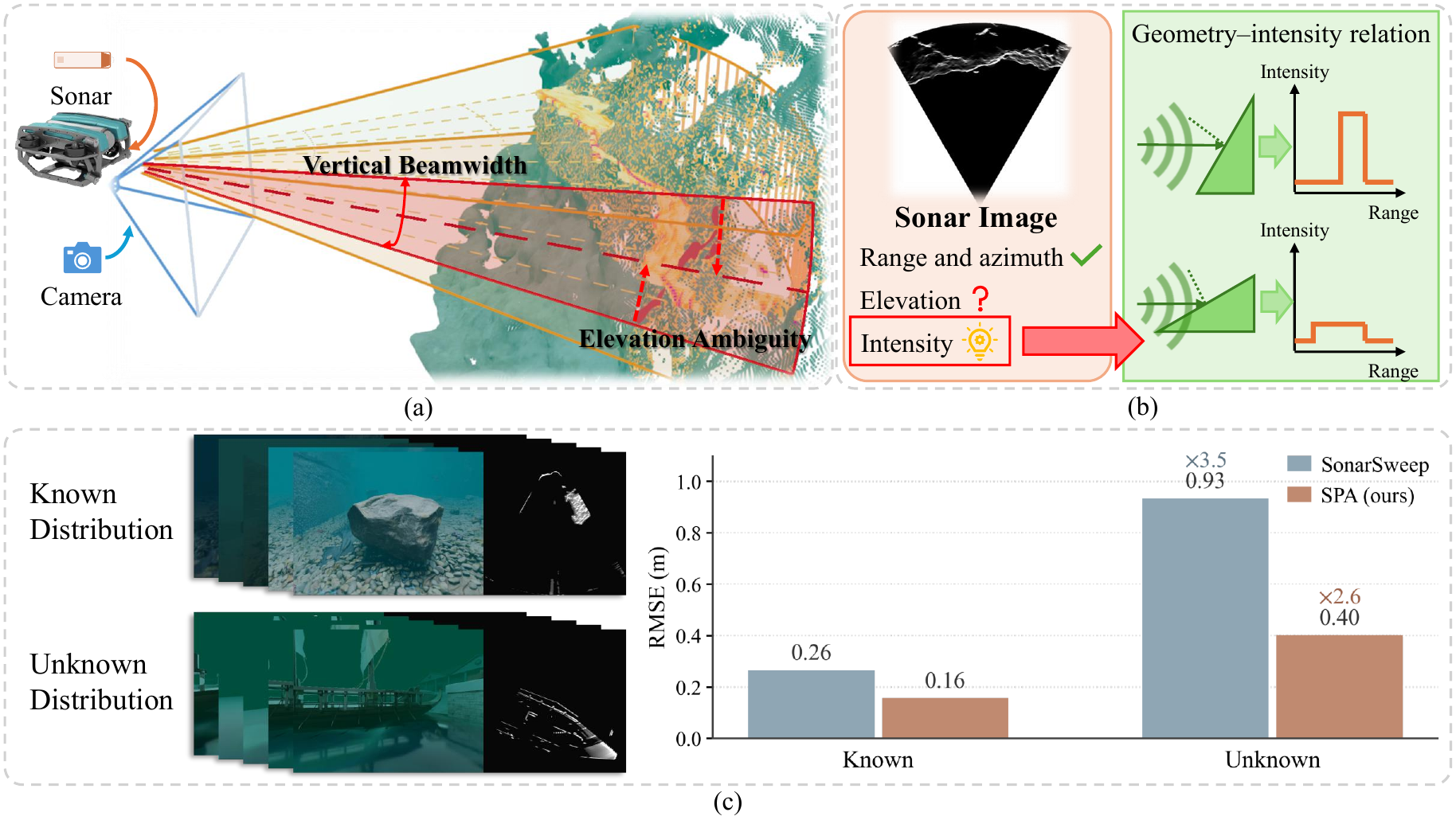}
	\caption{Camera--sonar imaging geometry. (a) Sonar provides range and azimuth but leaves elevation unresolved. 
	(b) Surface orientation affects echo intensity under otherwise comparable conditions. 
	(c) Image--sonar examples and depth RMSE on known and unknown distributions, demonstrating the superior robustness and accuracy of SPA on unseen data.}
	\label{FIG:1}
\end{figure*}

However, camera--sonar fusion faces a fundamental challenge arising from the inherent elevation ambiguity of forward-looking sonar \citep{negahdaripour2007epipolargeometryoptiacousticstereoimaging}.
As illustrated in Fig.~\ref{FIG:1}, forward-looking sonar acquires the range and azimuth of targets by transmitting a fan-shaped acoustic beam and receiving the reflected echoes.
Due to the finite vertical beamwidth, echoes from targets at the same range and azimuth but different elevations cannot be distinguished.
Consequently, even accurate acoustic range measurements cannot uniquely determine the spatial locations of the reflecting surfaces \citep{lv_rgb-sonar_2026,chen2026sonarsweepfusingsonarvision,qadri2024aoneusneuralrenderingframework}.

Existing methods \citep{lv_rgb-sonar_2026,chen2026sonarsweepfusingsonarvision} implicitly address this ambiguity by learning cross-modal feature associations from the scene distribution represented in the training data, achieving good performance on benchmark datasets.
However, the learned associations exhibit limited generalizability to unseen scenes with varying geometric structures and observation conditions.
This limitation is illustrated in Fig.~\ref{FIG:1}(c), where the baseline's depth error increases substantially on unknown-distribution data.

To address this challenge, we propose Slope Prior Adjustment (SPA), a camera--sonar fusion framework that exploits physical priors for accurate scene geometry recovery.
As illustrated in Fig.~\ref{FIG:1}(b), we observe that acoustic echo intensity varies significantly with surface geometry, implicitly encoding information about local scene geometry.
Motivated by this observation, we derive the Slope prior from the sonar imaging model to establish a physical relationship between echo intensity and surface slope.
This prior enables the recovery of coarse scene geometry directly from acoustic observations, providing a physical foundation independent of the training scene distribution.
Building upon this foundation, we introduce a vision-guided refinement network that exploits structural cues from images to adaptively refine the initial geometry.
Specifically, the network adjusts the elevations of sonar echoes under geometry-derived supervision while preserving their measured ranges.
Finally, the refined echoes are projected into the camera view to provide sparse metric depth constraints, which are propagated with guidance from visual structure to recover dense metric depth.

Our contributions are as follows:
\begin{itemize}

\item To address the inherent elevation ambiguity of forward-looking sonar in underwater depth estimation, we propose SPA, a camera--sonar fusion framework that exploits physical priors for accurate scene geometry recovery.

\item We model the relationship between surface slope and echo intensity based on the sonar imaging model, and use it to recover coarse scene geometry. We further design a vision-guided network to refine scene geometry by leveraging image structures.

\item Extensive experiments on the benchmark dataset demonstrate the superiority of SPA in underwater scene geometry recovery, achieving reductions of 40.9\% in depth RMSE and 27.5\% in Chamfer $L_1$ distance over the baseline method, while exhibiting improved generalizability across unseen scenes and varying sensor configurations.

\end{itemize}

%% file: sections/RW2.tex
\section{Related Work}\label{sec:related}

\subsection{Visual depth estimation}\label{sec:rel_vision}

Monocular depth estimation seeks to infer scene geometry from image appearance.
Early learning-based methods establish this relationship through supervised regression \citep{eigen2015predictingdepthsurfacenormals} or exploit geometric consistency for self-supervised learning \citep{godard2019diggingintoselfsupervised}.
To improve generalization across diverse scenes, subsequent studies adopt Transformer architectures \citep{ranftl2021visiontransformersdenseprediction} and increasingly diverse training datasets \citep{ranftl2022towardsrobustmonoculardepth,lin2025depthanything3}.
Generative priors learned by diffusion models further extend the ability to infer scene geometry from visual observations \citep{ke2024repurposingdiffusionbasedimage}.
While these advances improve the estimation of scene structure, many geometric applications require depth in physical units.
Recent metric depth models address this requirement by accounting for variations in camera parameters \citep{hu2024metric3dv2versatilemonocular,piccinelli2024unidepthuniversalmonocularmetric}.
Metric3D v2 introduces a canonical camera space, while UniDepth jointly estimates camera parameters and metric depth.
The accuracy of the recovered scale, however, remains dependent on the learned relationship between visual observations and physical distances.

Sparse depth measurements provide direct metric constraints that complement the geometric information inferred from images.
This complementarity motivates depth completion methods that exploit sparse measurements through sparsity-aware convolutions \citep{uhrig2017sparsityinvariantcnns} and integrate visual structure through RGB--depth fusion \citep{ma2018sparsedensedepthprediction} and image-guided refinement \citep{hu2021penettowardspreciseefficient}.
The integration of local and global features further improves the propagation of sparse geometric information across the image \citep{zhang2023completionformerdepthcompletionconvolutions}, while uncertainty-aware feature fusion helps accommodate non-uniform sampling patterns \citep{long2023sparsedcdepthcompletionsparse}.
With the development of pretrained visual models, recent methods increasingly exploit their learned geometric priors to complement sparse depth observations through depth prompting \citep{Park_2024_CVPR} or guided diffusion \citep{Viola_2025_ICCV}.
The effectiveness of these approaches relies on the association of sparse depth measurements with their corresponding image locations, which allows the measured distances to serve as local metric constraints.

\subsection{Underwater depth estimation}\label{sec:rel_sonar}

Underwater attenuation and scattering weaken the visual cues available for depth estimation \citep{hu2026fusingtransferredpriors,gao2026underwaterimagerestorationtransmission,zhou2026dinomambasemanticpriorguided}.
To accommodate these imaging characteristics, underwater monocular depth estimation methods exploit water-specific visual cues \citep{yu2023udepthfastmonoculardepth,guo2025cdudepth} and incorporate physical image formation models \citep{wang2024umonophysicalmodelinformed}.
The difficulty of acquiring underwater ground-truth depth further motivates the use of temporal geometric consistency \citep{amitai2022selfsupervisedmonoculardepthunderwater}, unsupervised single-image formulations \citep{gupta2019unsupervisedsingleimageunderwaterdepth}, and synthetic training data \citep{Zhang_2024_CVPR}.
Recent studies also adapt pretrained visual foundation models to underwater environments to exploit their learned geometric representations \citep{cai2025underwatermonocularmetricdepth}.
Despite improvements in visual depth estimation, recovering accurate metric distances from underwater images remains challenging.

To improve metric depth accuracy, recent studies introduce sparse geometric observations into underwater visual depth estimation.
TRUDepth integrates sparse depth measurements into monocular depth estimation \citep{ebner2023metricallyscaledmonoculardepth}, while SPADE exploits sparse measurements to recover the global scale of pretrained depth predictions and further refine their local structure \citep{zhang2025spadesparsityadaptivedepth}.
Although SPADE considers a sonar-like sampling pattern, its sparse depths are sampled directly from ground-truth depth maps and therefore have known image locations.
Exploiting actual acoustic measurements requires establishing their spatial relationship with visual observations.
For single-beam sonar, this relationship has been exploited by associating acoustic ranges with visual features to correct depth and map scale \citep{roznere2020underwatermonocularimage}, and by incorporating range measurements into self-supervised depth estimation \citep{liu2023deepunderwatermonocular}.

Forward-looking sonar provides a wider spatial coverage of acoustic range measurements, while its inherent elevation ambiguity complicates their integration with visual structure.
Sonar-only methods recover surface geometry from acoustic intensity and shadow cues \citep{coiras2007,aykin2013}, while ElevateNet \citep{debortoli2019elevatenet} learns to estimate the missing elevation from sonar images.
The availability of complementary visual information provides further geometric constraints for elevation recovery.
Neural implicit methods reconstruct surfaces from multiple posed sonar views \citep{qadri2022neuralimplicitsurfacereconstruction} or jointly optimize acoustic and optical observations, as in AONeuS \citep{qadri2024aoneusneuralrenderingframework}. These methods use multiple views for offline reconstruction. Here we seek metric depth from a single synchronized camera--sonar pair.
RSFNet \citep{lv_rgb-sonar_2026} projects echoes at a small set of fixed elevations and fuses the resulting depth maps with visual features.
SonarSweep \citep{chen2026sonarsweepfusingsonarvision} addresses camera--sonar fusion through plane sweeping \citep{yao2018mvsnetdepthinferenceunstructured}, constructing a cross-modal cost volume to learn geometric correspondences between the two modalities.
Both methods rely on learned associations to resolve ambiguity among fixed geometric hypotheses, which can limit transfer to new scenes or sensor configurations.
Our work explores the physical relationship between acoustic observations and scene geometry to initialize echo elevations and employs visual information to refine the resulting geometry.

%% file: sections/methods.tex
\section{Method}\label{sec:method}

\subsection{Problem definition and overall framework}\label{sec:method_overview}

\begin{figure*}
\centering
\includegraphics[width=\textwidth]{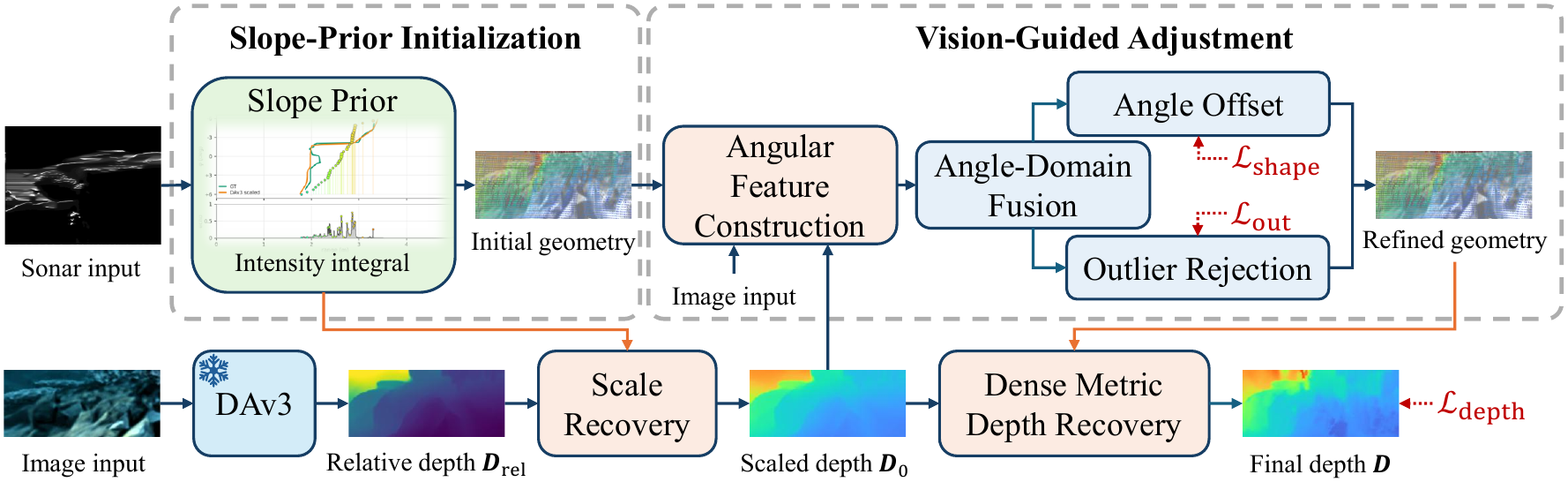}
\caption{Overall framework of SPA: slope-prior initialization, vision-guided adjustment, and dense metric depth recovery. 
}
\label{fig:framework}
\end{figure*}

As shown in Fig.~\ref{fig:framework}, SPA takes a sonar intensity image $I(r,\theta)$, where $r$ denotes range and $\theta$ denotes azimuth, and a synchronized camera image $C(\mathbf{x})$ at pixel $\mathbf{x}=(u,v)$ as input, with known camera intrinsics and sonar--camera extrinsics.
By constructing the Slope prior and refining the initial acoustic geometry through vision-guided adjustment, SPA recovers dense metric depth $D(\mathbf{x})$ within the common camera--sonar field of view.

We define a right-handed sonar frame with $x_s$, $y_s$, and $z_s$ pointing rightward, downward, and forward, respectively.
Each echo is parameterized by its range $r$, azimuth $\theta$, and elevation $\varphi$, with positive angles pointing rightward and downward from the forward axis.
The angular domains are $\theta\in[-\Theta_h/2,\Theta_h/2]$ and $\varphi\in[-\Theta_v/2,\Theta_v/2]$, where $\Theta_h$ and $\Theta_v$ denote the horizontal and vertical fields of view.
The sonar-to-camera transformation is defined by the extrinsics $(R_{s\rightarrow c},t_{s\rightarrow c})$. 
Given the elevation angle, each echo is converted into a 3D point $p_s$ in the sonar frame and then into $p_c$ in the camera frame:
\begin{equation}
p_{s}=\begin{bmatrix}x_s\\ y_s\\ z_s\end{bmatrix}=r\begin{bmatrix}\cos\varphi\sin\theta\\ \sin\varphi\\ \cos\varphi\cos\theta\end{bmatrix},\qquad
p_{c}=R_{s\rightarrow c}\,p_{s}+t_{s\rightarrow c}.
\label{eq:proj}
\end{equation}
\begin{samepage}
With camera intrinsics $(f_x,f_y,c_x,c_y)$, a camera-frame point $p_c=(x_c,y_c,z_c)^{\mathrm T}$ has image coordinates $(u,v)$ and depth $d$:
\begin{equation}
u=f_{x}\frac{x_{c}}{z_{c}}+c_{x},\qquad
v=f_{y}\frac{y_{c}}{z_{c}}+c_{y},\qquad
d=z_c.
\label{eq:pixel}
\end{equation}
\end{samepage}

\subsection{Slope-Prior Initialization}\label{sec:slope}

Although forward-looking sonar does not directly measure elevation, the geometry of a reflecting surface affects its acoustic response. 
According to the sonar imaging model \citep{aykin2013}, echo intensity depends on several factors, including acoustic propagation, surface reflectivity, and the angle of incidence. 
The incidence angle is of particular interest because it relates the measured intensity to the local surface orientation. 
By representing the surface at each azimuth as an elevation profile along range, we can express this geometric relationship in terms of the derivative of the profile. 
This motivates us to infer local elevation variations from echo intensities and integrate them along range. 
Following this intuition, we derive the Slope prior under a monotonic profile to establish an initial estimate of scene geometry.

To use visual structure as a geometric reference for refining the initial acoustic geometry, we need to resolve its scale ambiguity. 
The Slope prior preserves the measured acoustic ranges while incorporating intensity-derived geometric information into their spatial distribution. 
This distribution provides a physically grounded reference for recovering the global scale of monocular depth, allowing subsequent geometric refinement to focus on local structural discrepancies.

\subsubsection{The Slope prior model}\label{sec:slope_geo}
We build the prior from the intensity measured at a single sonar pixel.
Surface points whose ranges fall within the pixel's range--azimuth cell contribute to that measurement, and their elevation angles form the interval $\Phi(r,\theta)$.

By parameterizing the surface with the elevation angle~\citep{qadri2022neuralimplicitsurfacereconstruction}, the echo intensity can be expressed as the integral of the Lambertian angular response~\citep{brodjian2026singleviewseafloorrecovery} over $\Phi(r,\theta)$:
\begin{equation}
I(r,\theta)=\int_{\Phi(r,\theta)} T(r,\theta)\,\rho\cos\alpha\,G(\varphi,\theta)\,\mathrm{d}\varphi+\eta,
\label{eq:intensity}
\end{equation}
where $T$ denotes propagation attenuation, $\rho$ is the effective reflectivity, and $\eta$ represents the background noise removed during preprocessing.
The term $G(\varphi,\theta)\,\mathrm d\varphi$ represents the contributing surface-area element within an azimuth bin, where $G$ is the surface area per unit elevation angle.
The incidence angle $\alpha$ is defined between the surface normal and the ray toward the sonar.

For a given azimuth, we describe the surface as a polar profile $r=S(\varphi)$, with inverse $\varphi=S^{-1}(r)$.
To relate echo intensity to surface orientation, we adopt a local point-response approximation that treats propagation effects, reflectivity, and effective surface support as constant.
Under this approximation, a surface oriented more directly toward the sonar produces a stronger cosine response and covers a larger elevation interval per unit range.
At a fixed range, this leads to the following ordering:
\begin{equation}
I\uparrow\ \Rightarrow\ \cos\alpha\uparrow\ \Rightarrow\ \alpha\downarrow
\ \Rightarrow\ |(S^{-1})'(r)|\uparrow.
\label{eq:intensity_ordering}
\end{equation}

To express this relation geometrically, we neglect surface variation across the narrow azimuth bin and use the normal of its meridional profile.
The profile tangent is $S'(\varphi)\mathbf e_r+S(\varphi)\mathbf e_{\varphi}$ in the radial and angular unit directions.
This gives the incidence cosine:
\nopagebreak[4]
\begin{equation}
\begin{aligned}
\cos\alpha
&=\frac{S(\varphi)}{\sqrt{S(\varphi)^2+[S'(\varphi)]^2}}\\
&=\frac{r|(S^{-1})'(r)|}{\sqrt{1+[r(S^{-1})'(r)]^2}}.
\end{aligned}
\label{eq:cosalpha}
\end{equation}
At a fixed azimuth $\theta$, we approximate the measured intensity profile by the local response, $I_{\mathrm{loc}}(r)\approx I(r,\theta)$. Under the local point-response approximation, the response of a representative surface point is $I_{\mathrm{loc}}(r)=T(r)\rho\cos\alpha$.
Substituting Eq.~\eqref{eq:cosalpha} into this local response gives:
\begin{equation}
I_{\mathrm{loc}}(r)=\mathcal{A}(r)\,|(S^{-1})'(r)|,
\label{eq:intensityslope}
\end{equation}
where the multiplicative factor is:
\begin{equation}
\mathcal{A}(r)=\frac{T(r)\rho\,r}{\sqrt{1+[r(S^{-1})'(r)]^2}}.
\label{eq:A}
\end{equation}

\begin{figure}[t]
\centering
\includegraphics[width=\columnwidth]{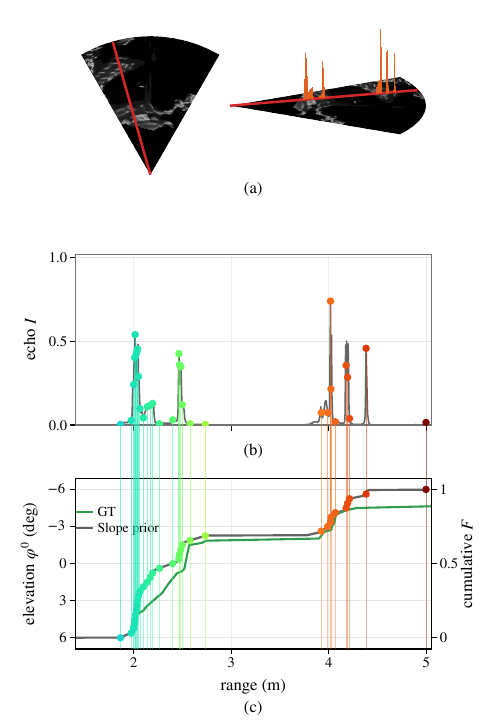}
\caption{
    Construction of the Slope prior along one azimuth column of a representative frame: (a) the sonar fan with the selected column marked and its echo profile extracted, 
(b) echo intensity, and (c) the resulting Slope prior against the ground-truth elevation profile, 
with the normalized cumulative elevation density $F$ on the right axis. 
}
\label{fig:slope}
\end{figure}

We define the Slope prior as a monotonic profile spanning the full vertical field of view, with nearer returns lying lower and farther returns lying higher in the sonar view (Fig.~\ref{fig:slope}(c)).
Under the downward-positive elevation convention in Section~\ref{sec:method_overview}, the first and last supported ranges, $r_{\min}$ and $r_{\max}$, are assigned to $+\Theta_v/2$ and $-\Theta_v/2$, respectively.
This ordering gives $S'(\varphi)<0$ and $(S^{-1})'(r)<0$, allowing the positive elevation density to be written using Eqs.~\eqref{eq:cosalpha}--\eqref{eq:A} as:
\begin{equation}
\begin{aligned}
m(r)&\equiv -(S^{-1})'(r)=\frac{I_{\mathrm{loc}}(r)}{\mathcal{A}(r)}\\
&=\frac{I_{\mathrm{loc}}(r)}{r\sqrt{[T(r)\rho]^2-I_{\mathrm{loc}}^2(r)}}.
\end{aligned}
\label{eq:slope_density}
\end{equation}
Integrating this derivative along range recovers the elevation profile:
\begin{equation}
S^{-1}(r)=S^{-1}(r_{\min})-\int_{r_{\min}}^{r}m(\tau)\,\mathrm{d}\tau,
\label{eq:profile_integral}
\end{equation}

Normalizing the accumulated elevation density gives the fraction of the total elevation change reached at range $r$:
\begin{equation}
F(r)=\frac{\displaystyle\int_{r_{\min}}^{r}m(\tau)\,\mathrm{d}\tau}
{\displaystyle\int_{r_{\min}}^{r_{\max}}m(\tau)\,\mathrm{d}\tau}.
\label{eq:slope}
\end{equation}

The initial elevation profile is then defined as $(S^{0})^{-1}(r)=\Theta_v\bigl(1/2-F(r)\bigr)$, mapping $F=0$ and $F=1$ to the lower and upper boundaries of the vertical field of view, respectively.

To initialize the echo geometry, we sample $N$ equally spaced elevations across the vertical field of view and select the corresponding measured echo ranges using the cumulative function $F_a$ of each azimuth column $a$:
\begin{equation}
\varphi^0_{a,k}=\Theta_v\left(\frac{1}{2}-q_k\right),\qquad
r^0_{a,k}=F_a^{-1}(q_k),
\label{eq:slot}
\end{equation}
where $q_k=k/(N-1)$ for $k=0,\dots,N-1$.
Here, $F_a^{-1}(q)$ selects the first supported measured range whose cumulative value reaches $q$; one echo may therefore support multiple sampled elevations.
Together with the column azimuth, these range--elevation pairs define the initial 3D positions of the echoes for vision-guided adjustment (Fig.~\ref{fig:slope}).

\subsubsection{Scale recovery}\label{sec:scale_recovery}

The relative depth $D_{\mathrm{rel}}$ predicted by the frozen monocular model provides a structural reference for elevation adjustment.
To facilitate subsequent camera--sonar fusion, we align its scale with acoustic measurements.
The Slope prior preserves the intensity--range information of the sonar observations, providing a metric reference for the scene's depth distribution and thereby enabling global scale estimation.

Let $d_{a,k}$ denote the depth of a projected echo. Writing its image position as $\mathbf{x}_{a,k}=(u_{a,k},v_{a,k})$, the log-ratio between its metric depth and the relative depth at the corresponding pixel is
\begin{equation}
l_{a,k}=\log d_{a,k}-\log D_{\mathrm{rel}}\left(\mathbf{x}_{a,k}\right).
\label{eq:logratio}
\end{equation}
We estimate the global log-scale $l^{*}$ by minimizing the absolute deviations from the candidate log-ratios. The exponential of $l^{*}$ gives the scale factor $s^{*}$ and the scaled dense prior $D_0$:
\begin{equation}
\begin{aligned}
l^{*}&\in\operatorname*{arg\,min}_{l\in\mathbb{R}}\sum_{(a,k)}\left|l-l_{a,k}\right|,\\
s^{*}&=\exp (l^{*}),\\
D_{0}&=s^{*}D_{\mathrm{rel}}.
\end{aligned}
\label{eq:scale}
\end{equation}
The minimizer of Eq.~\eqref{eq:scale} is the median of the candidate log-ratios.
The projected echoes and the scale-aligned prior $D_0$ provide the acoustic and visual geometry used by the adjustment module.

\begin{figure*}[t]
\centering
\includegraphics[width=\textwidth]{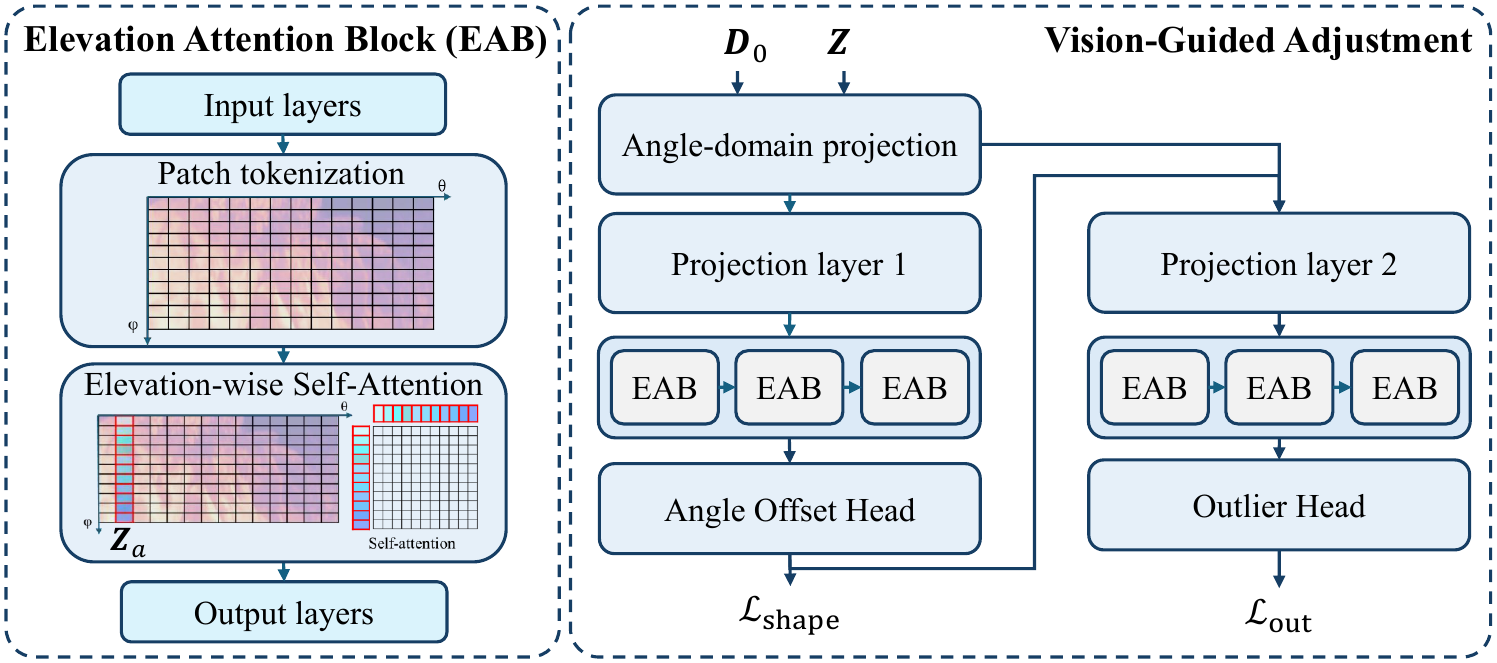}
\caption{Architecture of vision-guided adjustment. ADF processes features with EABs, and angle offset and outlier heads produce the two predictions. The expanded EAB performs elevation-wise self-attention within each azimuth column. $\mathbf Z$ denotes the full angular feature grid and $\mathbf Z_a$ its column at azimuth $a$.}
\label{fig:module}
\end{figure*}

\subsection{Vision-Guided Adjustment}\label{sec:adjust}

The coarse geometry recovered by the Slope prior can be further refined using visual structural information.
Since elevation is the unresolved geometric dimension of sonar observations, we formulate geometric refinement as a vision-guided elevation recovery process while preserving the measured ranges and azimuths.
However, some echoes may have ranges incompatible with the visible surface geometry, making them unsuitable as geometric constraints even after elevation adjustment.
We therefore jointly estimate elevation corrections and identify unreliable echoes to recover consistent surface geometry.

Accordingly, the network in Fig.~\ref{fig:module} is designed to organize acoustic and visual information in the angular domain, with dedicated feature encoding and attention mechanisms to capture geometric relationships across elevations within each azimuth.
Two complementary supervision mechanisms are introduced to constrain the shape of the recovered surface profiles and identify echoes incompatible with the observed geometry.

\subsubsection{Angle-Domain Fusion}\label{sec:adjust_module}

Angle-Domain Fusion (ADF) organizes the acoustic geometry and visual structure in a common angular domain, allowing their geometric relationships to be examined directly along the unresolved elevation dimension of sonar observations.
Specifically, we construct an $N_{\theta}\times N$ azimuth--elevation grid, where $N_{\theta}$ is the number of azimuth columns.
Each grid cell contains acoustic and visual features.
The acoustic features describe the initial echo geometry through the Slope prior's measured range, assigned elevation, and positional encodings.
For the visual features, we back-project $D_0$ into 3D and transform the points into sonar coordinates to sample visual geometry and appearance cues at the cell's azimuth and initial elevation $\varphi^0_{a,k}$.
These visual features provide a structural and appearance reference for refining the initial acoustic geometry.
The resulting feature grid is denoted by $\mathbf Z$, with $\mathbf Z_a$ representing its azimuth column.

Since the sampled elevations within the same azimuth jointly describe a surface profile, their refinement benefits from considering the relative geometric arrangement across elevations.
ADF aggregates local features into tokens and employs elevation attention blocks (EABs) to model these relationships through column-wise self-attention (Fig.~\ref{fig:module}).

The angle head predicts $h_{a,k}$, yielding an elevation offset $\Delta\varphi_{a,k}$ constrained by the vertical field of view:
\begin{equation}
\begin{aligned}
\Delta\varphi_{a,k}&=\Theta_{v}\tanh\left(h_{a,k}\right),\\
\varphi_{a,k}&=\operatorname{clip}\left(\varphi^{0}_{a,k}+\Delta\varphi_{a,k},-\Theta_{v}/2,\Theta_{v}/2\right),
\end{aligned}
\label{eq:offset}
\end{equation}
Since the adjustment acts only on the elevation angle, the sonar-measured range and azimuth remain unchanged.

The outlier head combines the fused features with the angle-regression output $h_{a,k}$ to predict echo outlier probabilities.
The prediction targets are echoes outside the visible surface's range envelope, for which no elevation angle yields a valid association.
Since multiple sampled elevations may select the same echo, we average their predicted logits and apply a sigmoid to obtain a single echo-level outlier probability.
We denote this probability by $\pi_{a,j}$ for the $j$-th range bin at azimuth $a$, with measured range $r_j$.
After outlier echoes are filtered out according to the predicted probability, the retained echoes are reprojected into the camera view with the adjusted elevation angles.

\subsubsection{Profile-shape and outlier supervision}\label{sec:adjust_sup}

During training, we derive two complementary forms of supervision from ground-truth surface profiles to guide elevation adjustment and outlier identification. 
The profile-shape loss constrains the relative geometric arrangement of echoes, while the outlier loss identifies echoes whose measured ranges are incompatible with the visible surface. 
Both losses complement the final depth loss by providing direct supervision for the intermediate geometric predictions.

\textbf{Profile-shape supervision.}
Although the measured ranges remain fixed during elevation adjustment, changing the predicted elevations changes the locations at which the reference surface profile is sampled and consequently the corresponding reference ranges.
Comparing the variation patterns of the measured and reference ranges therefore provides a means of constraining the relative elevation arrangement of echoes.

At each azimuth, calibrated ground-truth depth defines a reference surface profile, with $r^{\mathrm{gt}}_{a,k}$ denoting its range at the adjusted elevation $\varphi_{a,k}$.
We keep the measured ranges $r_{a,k}=r^0_{a,k}$ fixed and adjust the elevations so that their relative range variation agrees with the reference profile at the corresponding angles.
To compare profile shape independently of absolute range offsets and spans, we normalize the measured ranges and the reference ranges queried at the adjusted elevations separately within each column.
The fixed supervision pool $P_a$ contains sampled elevations whose initial rays intersect the reference surface; eligible columns contain at least three distinct measured ranges.
Using the respective extrema of the measured and queried reference ranges over $P_a$, we write
\begin{equation}
\begin{aligned}
\hat r_{a,k}&=\frac{r_{a,k}-r_a^{\min}}{r_a^{\max}-r_a^{\min}},\\
\hat r^{\mathrm{gt}}_{a,k}
&=\frac{r^{\mathrm{gt}}_{a,k}-r_a^{\mathrm{gt},\min}}
{r_a^{\mathrm{gt},\max}-r_a^{\mathrm{gt},\min}}.
\end{aligned}
\label{eq:norm}
\end{equation}
The profile-shape loss aligns these normalized ranges over the eligible columns $\mathcal V$:
\begin{equation}
L_{\mathrm{shape}}=
\frac{1}{|\mathcal V|}\sum_{a\in\mathcal V}
\frac{1}{|P_a|}\sum_{k\in P_a}
\left[\hat r_{a,k}-\hat r^{\mathrm{gt}}_{a,k}\right]^2.
\label{eq:shape}
\end{equation}

\textbf{Echo outlier supervision.} The ground-truth surface defines a range envelope $[r^{\mathrm{lo}}_a,r^{\mathrm{hi}}_a]$ at each azimuth.
Echoes outside it by more than the tolerance $\epsilon_o$ receive weak outlier labels:
\begin{equation}
y_{a,j}=\mathbb{1}\left[r_{j}<r^{\mathrm{lo}}_{a}-\epsilon_{o}\ \vee\ r_{j}>r^{\mathrm{hi}}_{a}+\epsilon_{o}\right].
\label{eq:outlier}
\end{equation}
We supervise the pooled probability $\pi_{a,j}$ with binary cross-entropy averaged over valid echo bins $\mathcal E$:
\begin{equation}
L_{\mathrm{out}}=\frac{1}{|\mathcal E|}\sum_{(a,j)\in\mathcal E}\mathrm{BCE}\left(\pi_{a,j},y_{a,j}\right),
\label{eq:out}
\end{equation}
The set $\mathcal E$ includes selected echo bins with valid initial elevations and a valid reference range envelope.

\textbf{Training objective.} We combine the geometric supervision with a depth loss $L_{\mathrm{depth}}$, the mean squared error between the final depth $D(\mathbf{x})$ and the ground-truth depth.
The total loss is
\begin{equation}
L=L_{\mathrm{depth}}+\lambda_{\mathrm{shape}}L_{\mathrm{shape}}+\lambda_{o}L_{\mathrm{out}}.
\label{eq:total}
\end{equation}
where $\lambda_{\mathrm{shape}}$ and $\lambda_o$ weight the profile-shape and outlier terms.

\subsection{Dense metric depth recovery}\label{sec:dense}

After elevation adjustment and outlier rejection, the retained echoes provide sparse metric constraints in the camera view.
Since these constraints are sparsely and unevenly distributed across the image plane, we use the scale-aligned monocular depth $D_0$ as a dense structural prior and propagate local depth corrections from acoustic anchors to recover dense metric depth.

Specifically, we project the retained echoes into the camera view via Eqs.~\eqref{eq:proj} and \eqref{eq:pixel}, forming sparse metric depth anchors.
Each anchor $i$ carries a subpixel position $\mathbf{x}_{i}$ and a depth $d_i$.
At each pixel, we cluster projected echoes by depth and retain the nearest cluster supported by independent echo groups.
Each group is a connected run of returns along range within one azimuth column.

To locally refine the dense prior, we express the discrepancy between each retained anchor and $D_0$ as a log-depth residual $e_i$:
\begin{equation}
e_{i}=\log d_{i}-\log D_{0}(\mathbf{x}_{i}),
\label{eq:resid}
\end{equation}
The log ratio makes the correction relative: the same $e$ denotes the same proportional offset at every range.

The residuals propagate on the image grid. The propagation weight $\mathcal{K}(\mathbf{x},\mathbf{x}_{i})$ combines spatial proximity, color similarity, and agreement of the prior depth along the segment connecting the anchor and the target pixel.
The propagated log-depth correction is
\begin{equation}
\hat{e}(\mathbf{x})=\zeta(\mathbf{x})\,\frac{\sum_{i}\mathcal{K}(\mathbf{x},\mathbf{x}_{i})\,e_{i}}{\sum_{i}\mathcal{K}(\mathbf{x},\mathbf{x}_{i})},
\label{eq:fill}
\end{equation}
where $\zeta(\mathbf{x})$ denotes the local acoustic support, which decreases with distance to the nearest anchored pixel and also depends on the acoustic evidence reaching the pixel.
The final dense depth map is
\begin{equation}
D(\mathbf{x})=D_{0}(\mathbf{x})\exp\!\left(\hat{e}(\mathbf{x})\right).
\label{eq:final}
\end{equation}

%% file: sections/experiments.tex
\section{Experiments}\label{sec:exp}

We evaluate SPA in terms of dense metric depth accuracy, 3D surface geometry, and generalization across scenes and sensor configurations.
Comparative experiments and ablation studies further examine the contributions of the Slope prior, vision-guided adjustment, and geometric supervision.

\subsection{Experimental settings}\label{sec:exp_settings}

\textbf{Datasets.}
We adopt the dataset introduced by SonarSweep \citep{chen2026sonarsweepfusingsonarvision} and follow its data splitting method, denoting this dataset as O.
To evaluate the generalizability of our method, we construct an additional scene set (E) from four open-source scenes using the same OceanSim simulator \citep{song2025oceansim}, sensor specifications, and data processing pipeline as SonarSweep.
The additional scenes provide greater diversity in scene geometry and sensor configurations, where UW-City and UW-Harbor are terrestrial assets adapted to underwater environments.
We denote the combined dataset as O+E, with its scene composition and data splits summarized in Table~\ref{tab:exp_data}.
The E test set comprises the unseen UW-Harbor scene and remounted sensor configurations in UW-City and Coral Reef (Remounted).
The Remounted subset shares camera poses with the O+E training set but uses different sonar mounting configurations.
Throughout the experiments, we use $A\rightarrow B$ to denote training on dataset $A$ and testing on dataset $B$.
We also evaluate zero-shot transfer on real underwater observations from the Underwater Multimodal Diver Dataset (UMDD) \citep{oh2026umdd,oh2026umdddata}.
\begin{table}[t]
\centering
\caption{Composition of the original (O) and additional (E) scenes. 
}
\label{tab:exp_data}
\small\setlength{\tabcolsep}{4pt}
\begin{tabular}{llrrrr}
\toprule
Set & Scene & Train & Val. & Test & Total \\
\midrule
O & Pool & 4{,}646 & 1{,}518 & 1{,}522 & 7{,}686 \\
\addlinespace
E & UW-City & 1{,}500 & -- & 100 & 1{,}600 \\
 & Coral Reef & 2{,}000 & -- & 100 & 2{,}100 \\
 & Reservoir & -- & 600 & -- & 600 \\
 & UW-Harbor & -- & -- & 900 & 900 \\
\midrule
O+E & & 8{,}146 & 2{,}118 & 2{,}622 & 12{,}886 \\
\bottomrule
\end{tabular}
\end{table}

\textbf{Comparison methods.}
We consider two categories of competing methods, including underwater-specific depth estimation methods and foundation model-based approaches.
For methods requiring sparse metric depth or scale recovery, we adopt nearest-peak association (NP) as a conventional means of extracting geometric information from sonar observations.
NP selects the first positive local intensity maximum at each azimuth and distributes $N$ copies of its range uniformly across the vertical field of view.

Underwater-specific methods include UDepth \citep{yu2023udepthfastmonoculardepth} for monocular depth estimation and TRUDepth \citep{ebner2023metricallyscaledmonoculardepth} for depth estimation using RGB images and NP-derived sparse depth. For direct camera--sonar fusion, we compare against RSFNet \citep{lv_rgb-sonar_2026} and SonarSweep \citep{chen2026sonarsweepfusingsonarvision}.

Foundation model-based approaches build on the pretrained Depth Anything 3 (DAv3) Metric-Large model \citep{lin2025depthanything3}.
We evaluate its native metric predictions and two variants that recover the global depth scale using the Slope prior (DAv3 + SP) and nearest-peak association (DAv3 + NP), respectively.

\textbf{Evaluation metrics.}
We evaluate both the accuracy of estimated depth maps and the quality of recovered 3D geometry.
For depth accuracy, we report root mean squared error (RMSE) and mean absolute error (MAE) in meters, absolute relative error (AbsRel), and threshold accuracy $\delta_1$ at a ratio of $1.25$.
We compute depth errors along the camera optical axis.
Valid pixels are selected based on a ground-truth radial distance of 0.5--4.5~m from the camera.

For geometric accuracy, we evaluate back-projected point clouds using Chamfer $L_1$ distance (CD-L1)~\citep{yu2021pointrdiversepoint} in meters and F1 at a 5~cm tolerance (F1@5cm).
CD-L1 measures the bidirectional average nearest-point distance between predicted and reference point clouds, while F1@5cm evaluates their geometric accuracy and completeness within a given tolerance.
Frame-level scores are weighted by the number of valid points.

\textbf{Implementation details.}
We use the pretrained DAv3 Metric-Large model as the frozen visual backbone of SPA.
The number of elevation slots $N$ is set to 33, and the outlier-label tolerance $\epsilon_o$ is set to 0.1~m.
All trainable baselines are trained on the same data splits using their respective recommended configurations.
Further implementation details are provided with the code.

\subsection{Main results}\label{sec:exp_main}

\begin{figure*}[tp]
\centering
\includegraphics[width=0.946\textwidth]{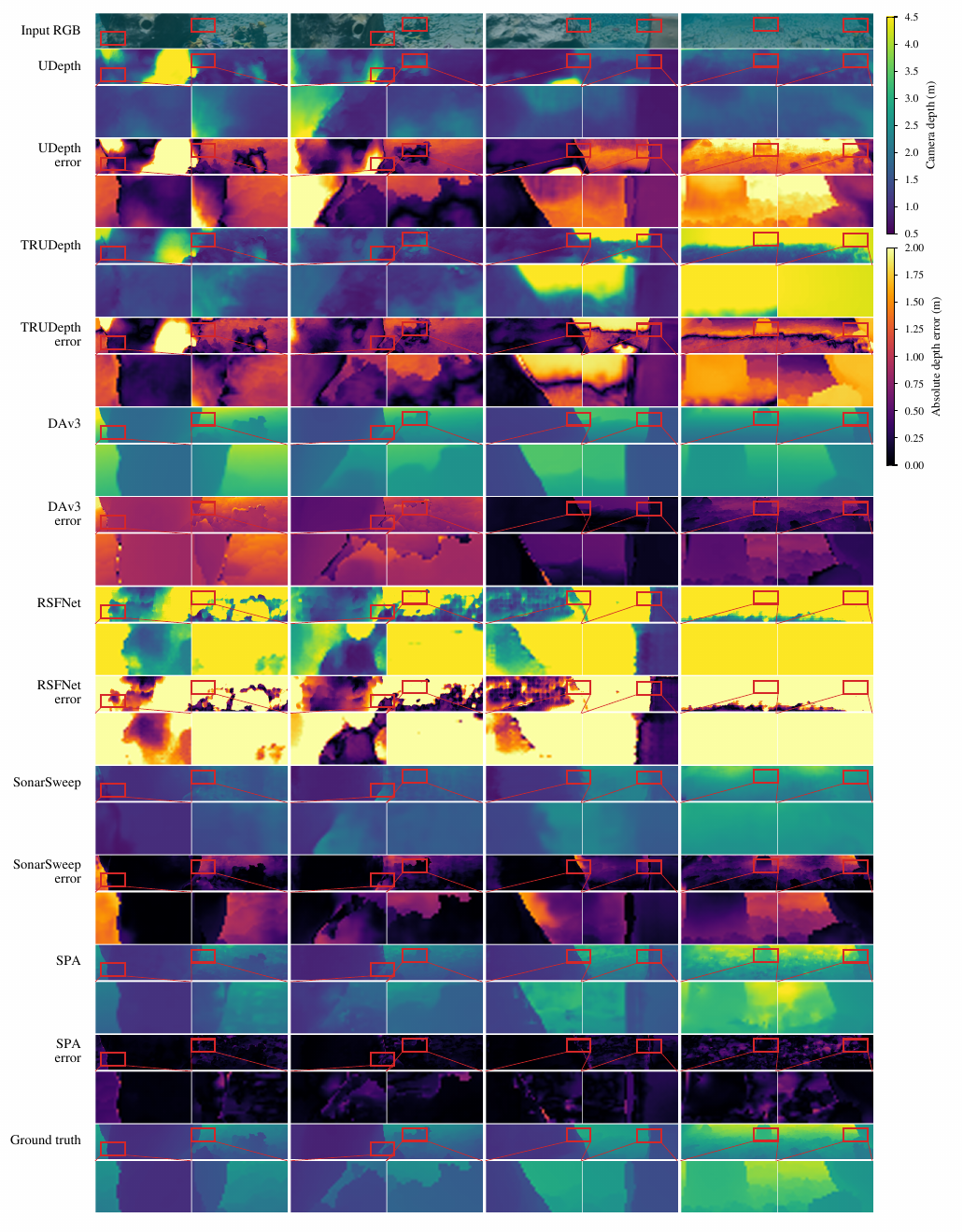}
\caption{Depth predictions and absolute errors on four frames from the bright pool sequence (O$\rightarrow$O). The insets enlarge the boxed regions. The depth and error color scales saturate at 4.5 and 2~m, respectively.
}
\label{fig:qual}
\end{figure*}

\begin{table}[t]
\centering
\caption{Quantitative comparisons on the original test set (O$\rightarrow$O). 
Bold values denote the best results in each column. 
}
\label{tab:exp_main}
\footnotesize\setlength{\tabcolsep}{4pt}
\begin{tabular}{@{}lrrrr@{}}
\toprule
Method & RMSE $\downarrow$ & MAE $\downarrow$ & AbsRel $\downarrow$ & $\delta_1$ $\uparrow$ \\
\midrule
UDepth (RGB) & 0.7779 & 0.4526 & 0.2514 & 0.6168 \\
TRUDepth (RGB+NP) & 0.8663 & 0.4735 & 0.2605 & 0.6273 \\
RSFNet & 3.5559 & 1.9096 & 0.9709 & 0.6408 \\
SonarSweep & 0.2647 & 0.1300 & 0.0605 & 0.9219 \\
DAv3 (native) & 0.8838 & 0.6998 & 0.3406 & 0.3872 \\
DAv3 + NP & 0.5282 & 0.3956 & 0.1778 & 0.5722 \\
DAv3 + SP & 0.1884 & 0.1278 & 0.0611 & 0.9827 \\
SPA (ours) & \textbf{0.1566} & \textbf{0.0932} & \textbf{0.0462} & \textbf{0.9859} \\
\bottomrule
\end{tabular}
\end{table}

Table~\ref{tab:exp_main} evaluates metric depth recovery on the original test set. SPA achieves the best results across all four metrics, reducing RMSE by 40.9\% relative to SonarSweep. Between the two scale-aligned variants, DAv3 + SP outperforms DAv3 + NP by a wide margin, showing that the Slope prior provides a much more reliable acoustic reference for global scale recovery. Using the same frozen backbone, SPA further improves all metrics by correcting residual local errors with the refined acoustic anchors.

Fig.~\ref{fig:qual} compares qualitative predictions and absolute error maps on the bright pool sequence. RGB-only methods and NP-based depth completion suffer from severe degradation under underwater appearance shifts, while RSFNet substantially overestimates depth on this sequence, which may reflect overreliance on the appearance of the training scenes. DAv3 better preserves overall scene structure but retains large metric scale errors. In contrast, SPA recovers accurate surface depths and sharp object boundaries across the scene.

\textbf{Generalization evaluation.}
To evaluate generalizability across different scenes and sensor configurations, we directly apply the O-trained models to the E test set without further training (Table~\ref{tab:transfer}).
SonarSweep and SPA exhibit increased depth errors on UW-Harbor due to the distribution shift.
However, SPA maintains a substantial advantage, which can be attributed to its geometric initialization based on the physical relationship between echo intensity and surface slope, reducing its reliance on learned scene statistics.
The subsequent elevation adjustment adapts this geometry to the visual structure of the current scene with less reliance on learned cross-modal associations, demonstrating the generalizability of the proposed fusion strategy.

\textbf{Effect of training data expansion.}
To further evaluate the proposed method on a larger and more diverse dataset, we train and evaluate all competing methods on O+E.
As shown in Table~\ref{tab:combined_training}, SPA achieves the best results across all four metrics and consistently outperforms scale alignment and SonarSweep.
This suggests that incorporating physically grounded geometric priors provides a more effective basis for generalization than relying solely on increased training diversity.

\begin{table}[t]
\centering\small\setlength{\tabcolsep}{4pt}
\caption{RMSE (m) by training set and test subset. Original is the O test set, and UW-Harbor and Remounted form the E test set. A dash denotes a training-free method.}
\label{tab:transfer}
\footnotesize\begin{tabular}{@{}llccc@{}}
\toprule
 & & O & \multicolumn{2}{c}{E}\\
\cmidrule(lr){3-3}\cmidrule(lr){4-5}
Train & Method & Original & UW-Harbor & Remounted\\
\midrule
O & RSFNet & 3.5559 & 2.7491 & 1.4731 \\
O & SonarSweep & 0.2647 & 0.9341 & 0.2803\\
-- & DAv3 + SP & 0.1884 & 0.3823 & 0.1391 \\
O & SPA & 0.1566 & 0.4018 & 0.0873\\
\bottomrule
\end{tabular}
\end{table}

\begin{table}[t]
\centering
\caption{Effect of combined training and evaluation (O+E$\rightarrow$O+E). 
Bold values denote the best results in each column. 
}
\label{tab:combined_training}
\footnotesize\setlength{\tabcolsep}{4pt}
\begin{tabular}{@{}lrrrr@{}}
\toprule
Method & RMSE $\downarrow$ & MAE $\downarrow$ & AbsRel $\downarrow$ & $\delta_1$ $\uparrow$ \\
\midrule
UDepth (RGB) & 0.4547 & 0.3079 & 0.1423 & 0.7400 \\
TRUDepth (RGB+NP) & 0.3443 & 0.2065 & 0.0878 & 0.8782 \\
RSFNet & 0.5598 & 0.3520 & 0.1544 & 0.7079 \\
SonarSweep & 0.3257 & 0.1474 & 0.0569 & 0.9313 \\
DAv3 (native) & 1.3363 & 1.0526 & 0.4324 & 0.2859 \\
DAv3 + NP & 0.5303 & 0.3897 & 0.1612 & 0.6356 \\
DAv3 + SP & 0.2577 & 0.1604 & 0.0660 & 0.9646 \\
SPA (ours) & \textbf{0.2390} & \textbf{0.1269} & \textbf{0.0526} & \textbf{0.9649} \\
\bottomrule
\end{tabular}
\end{table}

\begin{figure*}[t]
\centering
\includegraphics[width=\textwidth]{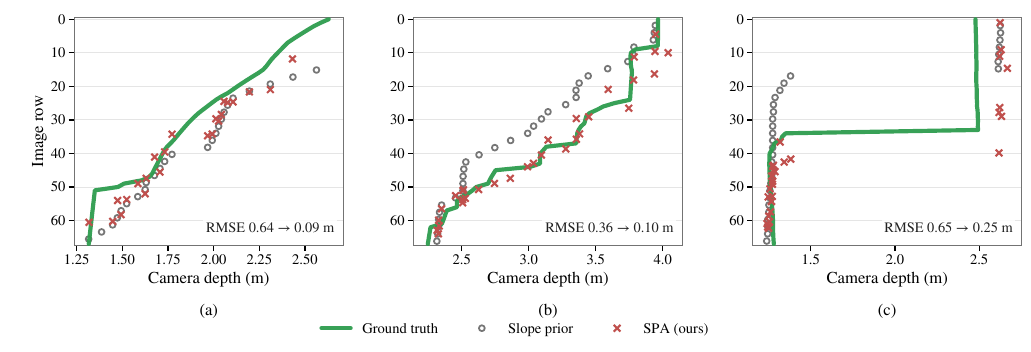}
\caption{Effect of the elevation-angle adjustment on individual echoes.
The text in each panel reports the RMSE over the echoes of that azimuth before and after adaptation.
}
\label{fig:profile}
\end{figure*}

\subsection{Ablation study}\label{sec:exp_ablation}

We conduct ablation studies to evaluate the effectiveness of the proposed Slope prior and the key designs of the geometry refinement module.
All ablations are evaluated on the O+E test set, with trainable variants trained on O+E train set.

\begin{table}[t]
\centering
\caption{Within-frame Spearman correlation $\rho$ between echo intensity and the cosine of the incidence angle. The last column gives the percentage of frames with positive correlation. Indented rows break down the Remounted subset by scene.}
\label{tab:intensity_orientation}
\footnotesize\setlength{\tabcolsep}{4pt}
\begin{tabular*}{\columnwidth}{@{\extracolsep{\fill}}lrrr@{}}
\toprule
Subset & Frames & Median $\rho$ & $\rho>0$ (\%) \\
\midrule
Original & 1{,}522 & 0.401 & 97.8 \\
UW-Harbor & 900 & 0.273 & 96.6 \\
Remounted & 200 & 0.238 & 75.5 \\
\quad UW-City & 100 & 0.002 & 51.0 \\
\quad Coral Reef & 100 & 0.305 & 100.0 \\
\midrule
O+E & 2{,}622 & 0.332 & 95.7 \\
\bottomrule
\end{tabular*}
\end{table}

\begin{table}[t]
\centering
\caption{Prior ablation on the combined test set (O+E), measured by RMSE (m). 
Bold values denote the best available results in each column; -- denotes an unavailable result.}
\label{tab:ablation_init}
\footnotesize\setlength{\tabcolsep}{5pt}
\begin{tabular}{@{}lccc@{}}
\toprule
Prior & Prior filling & Scale only & Full pipeline\\
\midrule
NP & 0.5303 & 0.5303 & --\\
UP & 0.4785 & 0.2862 & 0.2664\\
ZE & -- & -- & 0.2614\\
SP & \textbf{0.3131} & \textbf{0.2577} & \textbf{0.2390}\\
\bottomrule
\end{tabular}
\end{table}

\begin{table}[t]
\centering
\caption{Vision-guided adjustment ablation under O+E$\rightarrow$O+E.
Bold values denote the best results in each column.  
}
\label{tab:ablation_supervision}
\footnotesize\setlength{\tabcolsep}{4pt}
\begin{tabular}{@{}lrrrr@{}}
\toprule
Configuration & RMSE $\downarrow$ & MAE $\downarrow$ & AbsRel $\downarrow$ & $\delta_1$ $\uparrow$ \\
\midrule
SP + filling & 0.3131 & 0.1661 & 0.0706 & 0.9362 \\
w/o SS and OR & 0.3111 & 0.1652 & 0.0699 & 0.9366 \\
w/o OR & 0.2710 & 0.1532 & 0.0646 & 0.9561 \\
w/o SS & 0.2636 & 0.1625 & 0.0674 & 0.9625 \\
SPA & \textbf{0.2390} & \textbf{0.1269} & \textbf{0.0526} & \textbf{0.9649} \\
\bottomrule
\end{tabular}
\end{table}

\textbf{Effectiveness of the Slope Prior.}
To examine the ordering in Eq.~\eqref{eq:intensity_ordering}, we project ground-truth surface points into the sonar frame, excluding depth discontinuities and points outside the sonar field of view and range. Within each frame, we compute the Spearman correlation between denoised echo intensity and the cosine of the incidence angle derived from the local surface normal.

Table~\ref{tab:intensity_orientation} shows that stronger echoes generally correspond to surfaces facing the sonar more directly (positive correlation on 95.7\% of frames overall). This ordering holds across Original, UW-Harbor, and the remounted Coral Reef sequence, but weakens on UW-City, where vertical man-made structures and occlusions frequently violate the smooth monotonic-surface assumption. Intensity therefore provides a reliable directional cue for initializing the elevation profile, while leaving local elevation errors to be corrected by visual structure.

Table~\ref{tab:ablation_init} examines whether the intensity-guided construction provides a useful geometric starting point by comparing SP with NP, a uniform prior (UP), and zero-elevation initialization (ZE).
UP sets the elevation density $m(r)$ to a constant over the supported range, without intensity weighting.
It uses the inverse-CDF selection in Eq.~\eqref{eq:slot}, preserving measured echo ranges in the resulting geometry.
ZE initializes all echoes at zero elevation, leaving the recovery of surface geometry entirely to the subsequent vision-guided adjustment.
Prior filling applies dense completion to the fixed geometry without angle adjustment or outlier rejection; scale only uses the range distribution of the corresponding prior to align frozen DAv3 predictions; the full pipeline includes vision-guided adjustment, profile-shape supervision, outlier rejection, and filling.

With the prior fixed, SP consistently outperforms both NP and UP in prior filling and scale alignment. While both SP and UP preserve measured acoustic ranges, SP leverages the intensity--slope relationship to place echoes more consistently with the underlying surface geometry. In the full pipeline, SP also surpasses ZE, confirming that monotonic physical initialization is more effective than relying on the network alone to recover echo elevations.

\begin{figure*}[t]
\centering
\includegraphics[width=\textwidth]{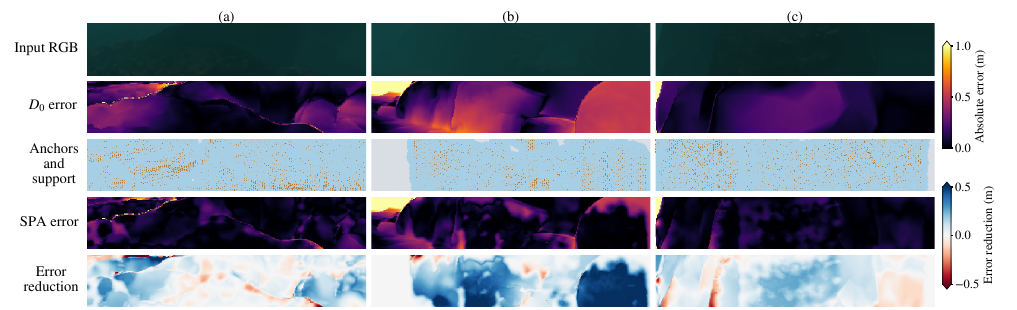}
\caption{Acoustic anchor support and depth errors on three green-water test frames under O$\rightarrow$O.
Retained anchors are marked in orange, and the visual reference is the scale-aligned DAv3 depth $D_0$.
Error reduction is the absolute error of $D_0$ minus that of SPA, with positive values indicating improvement (blue) and negative values indicating degradation (red).
}
\label{fig:confidence}
\end{figure*}

\begin{figure*}[!t]
\centering
\includegraphics[width=\textwidth]{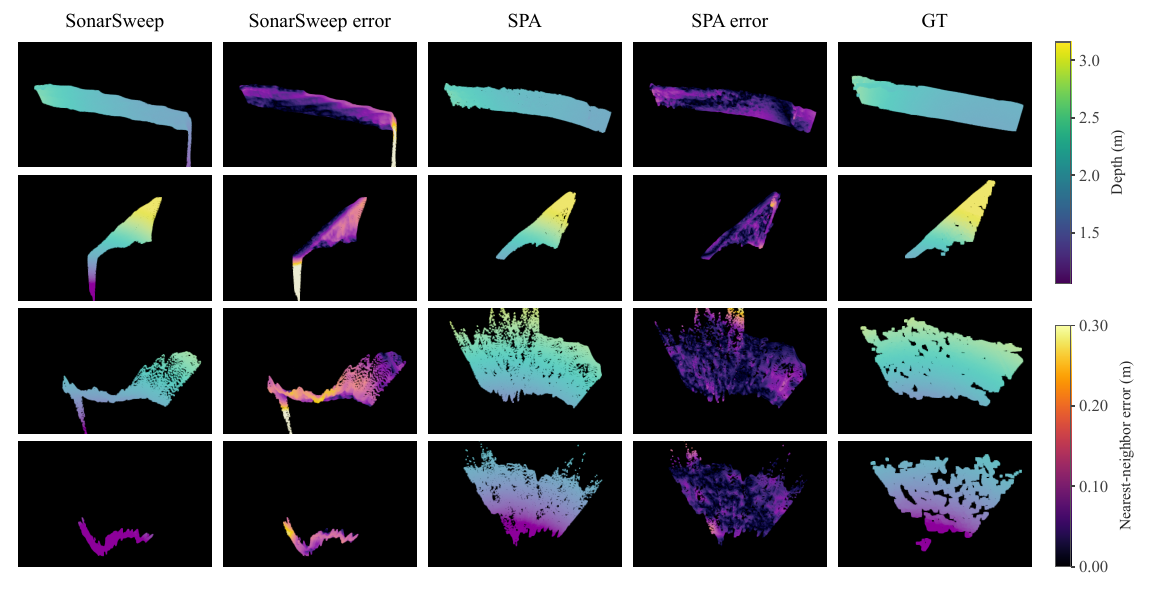}
\caption{Single-frame point clouds on the original test set.
Point colors in the error panels give the distance from each predicted point to the closest ground-truth point, following the CD-L1 evaluation.
}
\label{fig:cloud}
\end{figure*}

\begin{figure*}[t]
\centering
\includegraphics[width=\textwidth]{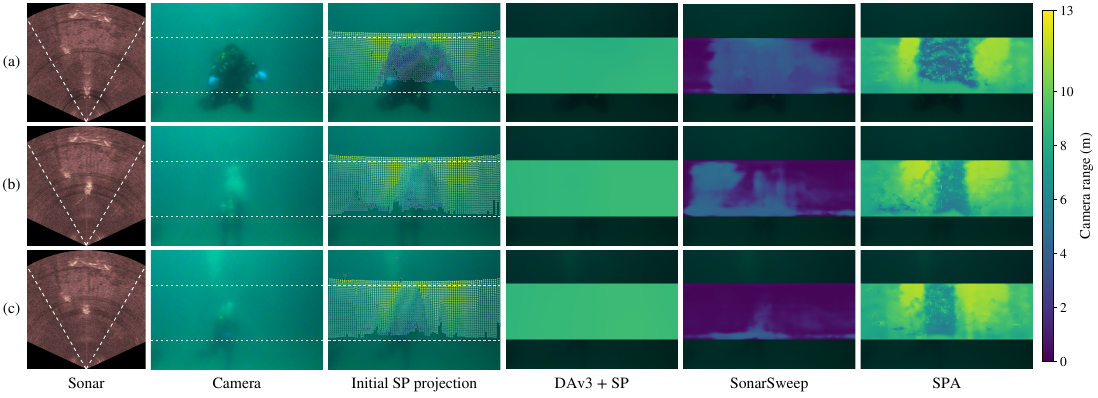}
\caption{Zero-shot qualitative results on UMDD \citep{oh2026umdddata}. The fifth column shows SonarSweep (original). Dashed lines indicate the evaluated sonar sector and output window, and colors in the four rightmost columns denote radial distance from the camera.}
\label{fig:umdd_qualitative}
\end{figure*}

\textbf{Effectiveness of Geometry Refinement Components.}
With SP initialization fixed, Table~\ref{tab:ablation_supervision} examines how geometric supervision enables vision-guided refinement through profile-shape supervision (SS) and supervised outlier prediction and rejection (OR).
The SP + filling row retains the fixed SP geometry and dense completion without angle adjustment or outlier rejection, while all learned variants use final depth supervision. 

Adding the adjustment network with final depth supervision alone produces little improvement over the fixed prior, suggesting that supervision in the image domain provides insufficient guidance for learning elevation adjustment. Additional geometric supervision is therefore introduced to explicitly constrain the refinement of the initial acoustic geometry.
Introducing SS improves depth estimation by guiding the adjustment of echo elevations to refine the shape of the initial surface. OR alone also yields a clear improvement by removing unreliable parts of the initial surface that would otherwise introduce erroneous depth constraints.
Their joint use achieves the best results across all four metrics, highlighting the complementary roles of surface shape refinement and outlier rejection in establishing accurate metric constraints.

The profiles in Fig.~\ref{fig:profile} illustrate this refinement at the echo level: accurate initial elevations are preserved while displaced echoes move into closer alignment with the scene structure.
Since the measured ranges remain fixed, these examples show how visual guidance improves the spatial placement of acoustic measurements through elevation adjustment.

\subsection{Effectiveness of refined acoustic geometry}\label{sec:exp_confidence}

Global scale alignment recovers the overall metric scale of monocular depth, but considerable local depth errors may remain. 
The sonar echoes with refined elevations provide local metric constraints to further correct these errors. 
As shown in Fig.~\ref{fig:confidence}, substantial error reductions can be observed in regions supported by acoustic anchors, demonstrating the effectiveness of the refined acoustic geometry in local depth correction.

\subsection{3D geometry evaluation}\label{sec:exp_3d}

\begin{table}[t]
\centering\small
\caption{Single-frame point-cloud evaluation. DAv3 + NP and DAv3 + SP use the same frozen backbone in both protocols. 
Bold values denote the best results in each column. 
}
\label{tab:cd}
\footnotesize\begin{tabular}{@{}llrr@{}}
\toprule
Protocol & Method & CD-L1 $\downarrow$ & F1@5cm $\uparrow$ \\
\midrule
O$\rightarrow$O & RSFNet & 1.7507 & 0.4286 \\
 & SonarSweep & 0.0961 & 0.7529 \\
 & DAv3 + NP & 0.3977 & 0.2162 \\
 & DAv3 + SP & 0.1374 & 0.5517 \\
 & SPA (ours) & \textbf{0.0697} & \textbf{0.7943} \\
\midrule
O$\rightarrow$(O+E) & RSFNet & 1.6327 & 0.2981 \\
 & SonarSweep & 0.1929 & 0.6368 \\
 & DAv3 + NP & 0.3700 & 0.2398 \\
 & DAv3 + SP & 0.1585 & 0.5032 \\
 & SPA (ours) & \textbf{0.0889} & \textbf{0.7233} \\
\bottomrule
\end{tabular}
\end{table}

We further evaluate whether this use of acoustic range constraints improves the fidelity of recovered 3D surfaces.
Table~\ref{tab:cd} reports CD-L1 and the F1 score at a 5~cm threshold for single-frame point clouds back-projected from the predicted depth.
SPA achieves the lowest Chamfer distance and highest F1@5cm under both protocols (Table~\ref{tab:cd}).

Global scale alignment moves the entire point cloud toward the correct range but preserves local distortions in the monocular prediction. Refined anchors let SPA correct the positions of individual surface regions. The gain in F1 over DAv3 + SP shows that the reduction in average distance is accompanied by better surface agreement at a fixed tolerance, consistent with Fig.~\ref{fig:cloud}.

\subsection{Evaluation on real underwater observations}
To evaluate zero-shot transfer beyond simulation, we apply SPA and SonarSweep trained on O+E to UMDD water-tank observations without fine-tuning and compare them with DAv3 + SP.
The scene appearance, camera intrinsics, sonar range (13~m), and approximate camera--sonar extrinsics all differ from those in simulation.
Across 154 frames with valid diver-mounted pinger references (Table~\ref{tab:umdd}), SPA performs best on all four metrics, with 62.3\% of estimates within 1~m of the reference. Compared with the original SonarSweep model, SPA reduces the median absolute error (MedAE) by 85.4\% to 0.755~m.
SonarSweep severely underestimates the diver's range, while extending its depth planes to 13~m leads to substantial overestimation.
This reversal highlights the sensitivity of learned plane-sweep matching to the sensor configuration.
Global scale alignment in DAv3 + SP leaves substantial range errors, whereas SPA uses local acoustic anchors to bring predictions closer to the reference.

\begin{table}[t]
\centering
\caption{Radial range errors (m) at diver-mounted pinger references on UMDD (154 frames). Extended denotes SonarSweep with its depth planes resampled up to 13~m.}
\label{tab:umdd}
\footnotesize\setlength{\tabcolsep}{3pt}
\begin{tabular*}{\columnwidth}{@{\extracolsep{\fill}}lrrrr@{}}
\toprule
Method & MAE $\downarrow$ & RMSE $\downarrow$ & MedAE $\downarrow$ & $\leq 1$~m $\uparrow$ \\
\midrule
SonarSweep (original) & 4.753 & 4.907 & 5.187 & 2.6\% \\
SonarSweep (extended) & 4.002 & 4.266 & 4.256 & 5.2\% \\
DAv3 + SP & 2.803 & 2.818 & 2.821 & 0.0\% \\
SPA (ours) & \textbf{1.106} & \textbf{1.538} & \textbf{0.755} & \textbf{62.3\%} \\
\bottomrule
\end{tabular*}
\end{table}

Fig.~\ref{fig:umdd_qualitative} shows representative qualitative results on UMDD. While DAv3 + SP predicts nearly uniform depth and SonarSweep fails to place the diver in front of the background, SPA separates the diver from the surrounding water in all three examples. Sparse acoustic returns and uncertainty in the camera--sonar extrinsics may contribute to the remaining boundary blur and local range errors.

%% file: sections/conclusion.tex
\section{Conclusion}\label{sec:conclusion}

We presented SPA, a camera--sonar fusion framework built on the Slope prior to address the elevation ambiguity that limits the geometric use of sonar measurements.
The Slope prior exploits the relationship between echo intensity and local surface slope to establish initial acoustic geometry for fusion with visual structure.
Vision-guided refinement adjusts this geometry while preserving measured ranges, yielding metric constraints for dense depth recovery.
Depth and point-cloud evaluations show improved metric accuracy and surface fidelity.
Ablations support the complementary roles of slope-prior initialization and geometrically supervised visual refinement, while tests on additional scenes demonstrate generalization across scenes and sensor configurations.

%% file: sections/appendix.tex
\section{Construction of the Slope prior}
\label{app:slope_details}

The local-response approximation in Section~\ref{sec:slope_geo} represents the contributing surface within a range--azimuth cell by a representative incidence angle.
With propagation, reflectivity, and effective surface support treated as constant within this approximation, the integral in Eq.~\eqref{eq:intensity} becomes proportional to the incidence cosine.
The effective support is absorbed into the local response coefficient.

For prior construction, the normalized echo intensity supplies a proxy for this cosine without separately estimating propagation attenuation and reflectivity.
Let $\bar I(r)\in[0,1]$ denote the normalized intensity at a fixed azimuth.
We use the monotone mapping $\chi(r)=\bar I(r)^{0.75}$, giving the relative elevation density from Eq.~\eqref{eq:slope_density}:
\begin{equation}
\widetilde m(r)=\frac{\chi(r)}{r\sqrt{1-\chi(r)^2}},\qquad 0<\chi(r)<1.
\label{eq:app_density_proxy}
\end{equation}
This mapping specifies a proxy for the normalized local response $I_{\mathrm{loc}}/(T\rho)$.
In the implementation, a positive modulation based on echo strength and local intensity contrast further weights this density before accumulation.

The resulting density is accumulated over supported range bins and normalized as in Eq.~\eqref{eq:slope}; the common bin width cancels for equally spaced ranges.
The cumulative share then allocates the vertical field of view and selects measured ranges for the sampled elevations in Eq.~\eqref{eq:slot}.